# From Data to Physics to Emergence: A Three-Tier Taxonomy of Artificial Intelligence

**Feng Gao[1,2], Yuelong Zhu[2]**

[1] *ZJU-HIC, Zhejiang University, Hangzhou, China*

[2] *Yutong Intelligent Computing (Hangzhou) Technology Co., Ltd, Hangzhou, China*

---

## Abstract

Contemporary artificial intelligence spans fundamentally different paradigms — large language models learning statistical patterns from data, physics-guided systems embedding natural laws into their architectures, and whole-brain emulations replicating biological neural architecture — yet existing taxonomies classify systems primarily by capability level, operational mechanism, or task domain, overlooking the ontological distinction in intelligence source. This paper proposes a three-tier taxonomy by epistemic foundation: **Data Intelligence** (statistical correlation), **Physical Intelligence** (causal laws), and **Emergent Intelligence** (structural construction from biologically faithful architecture). We formulate and analyze the testable theoretical hypothesis that Tiers 1 and 2 share a *paradigm-bound ceiling* — Data Intelligence faces a strong probabilistic bias toward its training distribution, while Physical Intelligence, even when discovering equations within a predefined operator space, remains bounded by its encoded theoretical vocabulary rather than originating paradigm-level conceptual frameworks. Tier 3 is exemplified by a digital *Drosophila* brain emulation built on the whole-brain FlyWire connectome. Without synaptic weight training in the brain model, it matches 91% of 164 empirically tested sensorimotor circuit predictions; when coupled to a biomechanical body simulation with pre-trained locomotion controllers, it produces walking, grooming, and feeding without task-specific reinforcement learning in the brain model. Together, these results demonstrate that functional circuit competence can emerge from biological architecture rather than task-specific brain programming. Moreover, independent embodied graph-controller benchmarks confirm that the intact biological connectome markedly outperforms degree-preserving rewired and random graphs, verifying that specific wiring topology carries functional information. This taxonomy provides a structured conceptual foundation for understanding AI limitations and predicting convergence pathways toward artificial general intelligence.

---

## 1. Introduction

### 1.1 Background and Motivation

The field of artificial intelligence has never been more diverse in its methods, ambitions, and underlying principles. On any given day, a researcher might examine a large language model (LLM) that generates human-like prose and follows complex instructions after large-scale pretraining and alignment with human feedback [1], review a physics-informed neural network that solves partial differential equations by encoding conservation laws into its loss function [2], or inspect a whole-brain emulation in which more than 125,000 digitally reconstructed neurons — wired according to the adult fruit fly connectome — accurately predict sensorimotor circuit responses without synaptic weight training in the brain model [3] and, when coupled to a biomechanical body simulation with pre-trained locomotion controllers, produce grooming, walking, and feeding behaviors without task-specific reinforcement learning of the brain [4, 5]. These systems are all called “artificial intelligence,” yet the resemblance is almost entirely in their outputs, not in their ontological foundations. One learns from data, another is built from laws, and the third emerges from structure.

This diversity of mechanism is not merely cosmetic; it carries deep implications for what each system can know, how it can fail, and whether its capabilities can scale toward general intelligence. Large language models such as GPT and Claude represent what we term *Data Intelligence* — systems whose knowledge is derived entirely from statistical patterns extracted from massive corpora [6]. Their capabilities, including chain-of-thought reasoning, in-context learning, and code generation, arise from scaling transformer architectures to unprecedented parameter counts, exhibiting apparent phase-transition-like emergent abilities [7]. Yet these same systems are fundamentally constrained by the distribution of their training data: they excel at interpolating within known patterns but lack causal grounding, epistemic validation, or the capacity to recognize when their outputs contradict physical reality [6].

Physics-informed machine learning represents a second, qualitatively different paradigm. At its most direct, physics-informed neural networks (PINNs) embed differential equations into their loss functions, enabling them to solve forward and inverse problems involving nonlinear partial differential equations with minimal observational data [8]. More broadly, Physical Intelligence encompasses any system whose architecture or inductive biases are shaped by established scientific laws — from neural operators learning mappings between infinite-dimensional function spaces [8-10], to symmetry-aware graph neural networks trained on first-principles quantum mechanical calculations for materials discovery [11], to geometric deep learning models employing SE(3)-equivariant structural reasoning via Invariant Point Attention for protein structure prediction [12]. These systems do not learn *from* data in the conventional sense; they derive their predictive power from the correctness of the physical principles embedded in their design — whether those principles enter through the loss function, the network architecture, or the representation space. When AlphaFold2 predicts protein structures with near-experimental accuracy, it does so by integrating evolutionary sequence patterns with geometric constraints derived from the physical chemistry of amino acid interactions [12]. When GNoME discovers 2.2 million novel crystals, it does so by pairing symmetry-aware graph neural networks with active-learning loops anchored in Density Functional Theory (DFT) and thermodynamic convex-hull stability screening [11]. Both exemplify Physical Intelligence — intelligence grounded in the formal structure of the natural world.

A third paradigm has emerged from the convergence of connectomics and computational neuroscience. The FlyWire consortium mapped the brain of an adult *Drosophila melanogaster* female, which contains 139,255 neurons and over 50 million chemical synapses [13]. Using an earlier FlyWire snapshot, Shiu et al. built a whole-brain leaky integrate-and-fire model from synaptic connectivity and predicted neurotransmitter identities. Of 164 empirically tested sensorimotor circuit predictions, 91% agreed with experimental observations [3]. Eon Systems subsequently coupled a related spiking brain model to the NeuroMechFly v2 biomechanical simulation. The system produced walking, grooming, and feeding using hand-designed mappings from descending neurons to motor controllers, including locomotion controllers pre-trained by imitation learning [4, 5]. This is *Emergent Intelligence* — intelligence whose core circuit dynamics arise not from learned statistical patterns or integrated physical laws, but from the faithful replication of biological neural architecture.

Each of these paradigms represents a distinct answer to the question of where intelligence comes from. Data Intelligence answers: from correlation. Physical Intelligence answers: from causation. Emergent Intelligence answers: from construction — from the structure itself.

## 1.2 Research Gap and Problem Statement

Despite the profound heterogeneity described above, the dominant frameworks for classifying AI systems remain mostly one-dimensional. The nearly ubiquitous Artificial Narrow Intelligence (ANI) / Artificial General Intelligence (AGI) / Artificial Superintelligence (ASI) taxonomy classifies systems exclusively by their capability relative to human intelligence [14, 15]. Bostrom’s influential sub-classification of superintelligence into speed, collective, and quality variants further refines the *degree* of intelligence but does not address its *nature* [15]. Huang and Rust’s four-intelligence hierarchy (mechanical, analytical, intuitive, empathetic), grounded in Sternberg’s triarchic theory, again asks how intelligently a system performs service tasks, not what kind of intelligence it embodies [16].

Capability-grading frameworks such as ANI/AGI/ASI share a common assumption: that intelligence can be ordered along a capability scale benchmarked against human performance. They ask, in effect, “How smart is this system?” Even multidimensional frameworks — whether functional or cognitive-skill based — focus on what tasks a system performs or how it operates rather than on “What kind of intelligence is this?” Prevailing taxonomies rarely distinguish AI systems by the ontological source of their intelligence: whether it is learned from data, encoded from laws, or emergent from structure. This omission is not merely academic; it has concrete consequences for how researchers set priorities, how policymakers assess risk, and how the public reasons about the limits and possibilities of artificial minds.

## 1.3 Contribution Statement

This paper proposes a three-tier taxonomy of artificial intelligence that classifies systems by the source of their intelligence rather than by their capability relative to humans. The four principal contributions are:

**First**, we introduce a three-tier framework distinguishing Data Intelligence (intelligence learned from data, exemplified by large language models), Physical Intelligence (intelligence encoded from natural laws, exemplified by physics-informed neural networks and AI-driven scientific discovery), and Emergent Intelligence (intelligence emergent from biological neural structure, exemplified by whole-brain emulation and connectome-faithful simulation).

**Second,** we provide a systematic characterization of each tier’s epistemic foundations, intrinsic capabilities, and fundamental boundaries. For Data Intelligence, we analyze the paradigm-bound ceiling imposed by training-data distribution and the Shechtman problem — the systematic bias against paradigm-shifting discoveries that overturn established consensus. For Physical Intelligence, we examine the law-grounded nature of its knowledge and distinguish equation identification within predefined operator libraries from genuine paradigm-level conceptual innovation. For Emergent Intelligence, we assess the connectome-to-function gap and the conditions under which biological structure can yield functionally competent behavior [3, 4].

**Third,** we formulate the testable theoretical hypothesis of a paradigm-bound ceiling shared by Tiers 1 and 2 — both Data Intelligence and Physical Intelligence are strongly constrained by the epistemic paradigms in which they operate. We argue that this shared ceiling represents a deep structural limitation that may ultimately require architectures capable of paradigm-level self-modification — a property we hypothesize is most plausibly approached through Tier 3.

**Fourth**, we discuss the implications of this taxonomy for AGI research, interdisciplinary collaboration, and responsible development, examining the convergence hypothesis that artificial general intelligence may arise not through the scaling of any single tier but through the principled integration of all three.

## 1.4 Paper Organization

The remainder of this paper is organized as follows. Section 2 reviews related work, systematically surveying existing taxonomies and positioning our source-based taxonomy against each. Section 3 develops the three-tier framework in detail. Section 4 examines the paradigm-bound ceiling, the embodiment imperative, hybrid futures, and governance. Section 5 concludes with principal takeaways and future directions.

# 2. Related Work

## 2.1 Existing AI Taxonomies

### *2.1.1 Capability-Based Classification and Its Limitations*

The dominant framework in both academic and policy discourse classifies AI by capability level relative to human cognition: Artificial Narrow Intelligence (ANI) for specific tasks, Artificial General Intelligence (AGI) for human-level cognition across domains, and Artificial Superintelligence (ASI) for intelligence surpassing humans in all domains [14, 15]. Bostrom refined ASI into speed, collective, and quality variants [15], the EU AI Act introduced General Purpose AI (GPAI) as a regulatory category [17], and Morris et al. operationalized progress toward AGI through a capability matrix crossing performance depth (from emerging to superhuman) with generality breadth and autonomy [18].

This framework’s fundamental limitation is that it classifies systems by *how closely they approximate human intelligence* rather than by *what kind of intelligence they embody*. A language model trained on text corpora and a physics-informed neural network that solves partial differential equations may both be classified as ANI, yet derive their capabilities from fundamentally different sources — statistical patterns versus encoded physical laws. This conflation obscures structural differences between intelligence paradigms and offers limited guidance for research investment or system design.

### *2.1.2 Functional Classification*

A complementary line of work categorizes AI by operational mechanism. The four-type functional taxonomy — reactive machines, limited-memory systems, theory-of-mind AI, and self-aware AI — traces a trajectory from systems responding to current inputs without memory through systems leveraging past data to hypothetical systems possessing consciousness [19]. Agency-based extensions classify AI by autonomy level, from reactive rule-based systems to fully self-directed agents [14, 20].

This taxonomy’s contribution lies in its focus on *how* systems operate, yet it remains anthropocentric: each stage represents incremental progress toward human-like cognition. It does not distinguish between a limited-memory system that learns from data and one that encodes physical laws. Searle’s Chinese Room argument [21] anticipated this gap — functional equivalence with human behavior does not entail equivalent underlying mechanisms.

### *2.1.3 Intelligence-Type-Based Frameworks*

A third thread adapts theories of human intelligence to classify AI. Cognitive models — such as Sternberg’s triarchic theory of analytical, creative, and practical intelligence [22] — provide multidimensional lenses for assessing cognitive skill profiles beyond monolithic scalar benchmarks. Gardner’s multiple intelligences theory [23] was adapted by Cichocki and Kuleshov into a comprehensive taxonomy categorizing systems by cognitive skills spanning social, emotional, and ethical dimensions [24]. Huang and Rust’s influential four-intelligence framework for service AI — mechanical, analytical, intuitive, and empathetic — draws on Sternberg’s theory and Goleman’s emotional intelligence research to predict the order of AI task replacement [16].

These frameworks recognize that intelligence is multifaceted, yet remain *capability-type* taxonomies: they classify by the *kind of task* a system performs rather than by the *source* from which that capability originates.

## 2.2 Physics-Informed AI and Scientific Machine Learning

### *2.2.1 Physics-Informed Neural Networks and Neural Operators*

Physics-informed neural networks (PINNs), introduced by Raissi et al. [2], embed differential equations into neural network loss functions, solving forward and inverse problems involving nonlinear PDEs without massive labeled datasets. Karniadakis et al.’s review established PINNs as a field, demonstrating simultaneous fitting of observational data and satisfaction of governing equations through automatic differentiation [8]. Neural operators extended this paradigm by learning mappings between infinite-dimensional function spaces — the Fourier Neural Operator [9] and DeepONet [10] achieving discretization invariance and orders-of-magnitude speedups over conventional solvers.

This work represents *Physical Intelligence*: capabilities arising from encoded causal laws rather than learned statistical correlations. PINNs can operate with minimal labeled data because physical laws provide a priori constraints [8]. However, Krishnapriyan et al. identified fundamental optimization failure modes — including severely ill-conditioned loss landscapes on complex PDEs [25] — while Wang et al. analyzed PINN training pathologies through a neural tangent kernel perspective, characterizing spectral bias and gradient-rate discrepancies across loss terms [26]. Physical Intelligence excels within known frameworks but, as Kuhn’s analysis of scientific revolutions would predict [27], does not create new paradigms.

#### *2.2.2 AI for Science: Discovery Within Established Paradigms*

AI systems operating at the frontier of Physical Intelligence have achieved landmark results. AlphaFold2, developed by Jumper et al., achieved near-experimental accuracy in protein structure prediction by integrating deep learning with biophysical principles [12]. The AlphaFold Protein Structure Database now provides predicted structure coverage for over 214 million protein sequences [28], and AlphaFold’s developers received the 2024 Nobel Prize in Chemistry. GNoME discovered 2.2 million new crystal structures — including roughly 380,000 (384,781 in the released dataset) newly identified thermodynamically stable materials — using graph neural networks trained on Density Functional Theory data [11].

These achievements illustrate Physical Intelligence’s boundaries. AlphaFold predicts static structures with high fidelity across ordered domains, yet proteome-scale analyses show that low-confidence predictions closely track intrinsically disordered regions — which previous studies cited in the human-proteome analysis estimate account for roughly 37%–50% of residues in the human proteome and lack a single rigid conformation [12, 29]. GNoME’s predictions remain limited to DFT-approximated crystalline compounds [11]. Such systems excel at “normal science” — prediction within established paradigms — without performing paradigm-shifting discoveries.

### 2.3 Whole Brain Emulation and Emergent Intelligence

#### *2.3.1 Connectomics: From C. elegans to Drosophila*

Connectomics provides the structural foundation for a distinct intelligence paradigm. The first complete connectome, *C. elegans* (302 neurons, ~7,000 synapses), was mapped in 1986 [30]; yet a complete anatomical connectome alone does not uniquely determine the functional dynamics required for comprehensive behavioral emulation (Section 3.4.5). The landmark FlyWire consortium mapped the first complete adult *Drosophila* brain connectome — 139,255 neurons and over 50 million synapses in the v783 release — across nine *Nature* papers in October 2024 [13]. The scale challenge is formidable: a human connectome at synapse resolution would require approximately one zettabyte of data [31].

#### *2.3.2 Digital Brain Emulation and the Emergence of Behavior*

The transition from static maps to dynamic simulations represents the frontier of *Emergent Intelligence*. Shiu et al. transformed the FlyWire v630 connectome snapshot (127,978 neurons) into a whole-brain spiking network model, matching 91% of 164 empirically tested sensorimotor circuit predictions — validated against optogenetic and calcium-imaging experiments in living flies [3]. Wang-Chen et al. developed the NeuroMechFly v2 biomechanical simulation of adult *Drosophila*, enabling closed-loop embodied sensorimotor control including locomotion, multimodal navigation, and connectome-constrained visual tracking [4]; subsequent engineering integration (reported in a non-peer-reviewed technical post by Eon Systems) coupled Shiu et al.’s untrained whole-brain model to NeuroMechFly v2 via hand-selected descending-neuron interface mappings and modified pre-trained imitation-learning walking controllers, producing walking, grooming, and feeding behaviors without reinforcement learning of the brain model [5]. Independently, the FlyGM study instantiated the biological connectome as a graph neural network policy trained via imitation and reinforcement learning, showing that intact connectome topology markedly outperformed degree-preserving rewired graphs, Erdős–Rényi random graphs, and standard multilayer perceptrons as an embodied locomotion controller — confirming that evolved wiring topology provides a strong functional inductive bias [32].

Sandberg and Bostrom’s foundational WBE Roadmap identified scanning, translation, and simulation as the three required capabilities [33]; while simulation has advanced, scanning throughput remains the critical bottleneck.

## 2.4 Positioning

### *2.4.1 Comparison with Existing Frameworks*

Table 1 situates our taxonomy against existing frameworks across four dimensions.

*Table 1. Comparison of the proposed taxonomy against existing frameworks.*

| Framework / Taxonomy | Basis of Classification | Key Categories | Limitation Addressed by Our Work |
| --- | --- | --- | --- |
| ANI / AGI / ASI & Levels of AGI [14, 15, 18] | Capability relative to humans | Narrow, General, Super; Performance × Generality levels | Conflates systems with different ontological sources at same capability level |
| Functional 4-type [19] | Operational mechanism | Reactive, Limited-memory, Theory-of-mind, Self-aware | Describes *how* systems work but not *where* intelligence originates |
| Sternberg triarchic [22] | Cognitive skill type | Analytical, Creative, Practical | Classifies by intelligence *variety*, not by source generating each variety |
| Gardner / Cichocki [23, 24] | Cognitive domain | Linguistic, Spatial, Logical-mathematical | Maps human intelligence types onto AI without distinguishing mechanisms |
| Huang & Rust [16] | Service task requirement | Mechanical, Analytical, Intuitive, Empathetic | Service-specific; does not generalize to scientific or emergent systems |
| PINN / Neural Operators [2, 8-10] | Physics integration method | Soft-constraint, Hard-constraint, Operator learning | Classifies by *how* physics is encoded, not by physics as an intelligence source |
| AI for Science [11, 12] | Scientific domain | Protein prediction, Materials discovery, Drug design | Domain-specific; does not recognize commonality across law-grounded systems |
| Connectomics / WBE [13, 33] | Emulation fidelity / mapping resolution | Functional, Compartmental, Synaptic/Nanoscale, Molecular | Focuses on mapping methodology, not on intelligence emerging from structure |
| **Our framework** | **Ontological source of intelligence** | **Data, Physical, Emergent** | — |

### *2.4.2 Classification by Ontological Source*

Our framework complements and differs from prevailing capability-, mechanism-, and domain-based taxonomies in a single, consequential respect: we classify AI systems by ontological source rather than by capability level, operational mechanism, or task domain. Data Intelligence derives capabilities from statistical patterns in information. Physical Intelligence derives capabilities from laws of nature integrated into its design. Emergent Intelligence derives capabilities from dynamic properties of biologically faithful neural architectures.

Human-relative capability frameworks typically ask, “How close is a system to human-level capability?” — a question that becomes unanswerable as systems surpass humans in narrow domains while failing at tasks trivial for children. Our framework asks, “Where does the intelligence come from?” — a question with determinate answers that reveal structural complementarities, fundamental limitations, and viable paths toward more capable systems.

# 3. The Three-Tier Taxonomy

## 3.1 Overview of the Framework

### *3.1.1 Three Tiers Defined by Epistemic Foundation*

The taxonomy classifies AI systems by epistemic foundation — the fundamental relationship each system maintains with the structure of reality. Three tiers form a hierarchy progressing from correlation through causation to construction as shown in Figure 1.

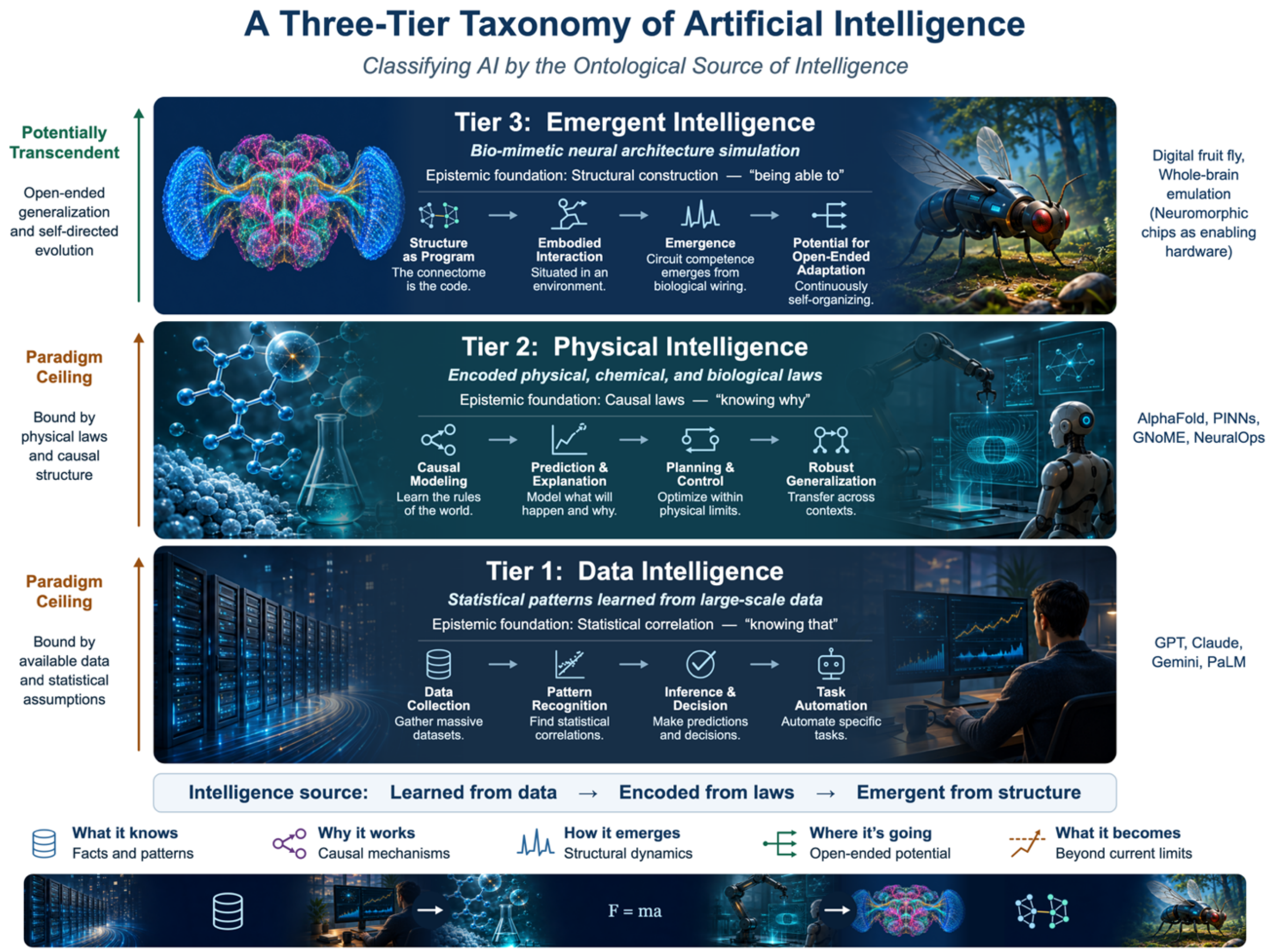

*Figure 1. The three-tier taxonomy of artificial intelligence. Data Intelligence operates on statistical correlation; Physical Intelligence on causal laws; Emergent Intelligence on structural construction from biologically faithful neural architecture (with neuromorphic hardware serving as a cross-tier enabling substrate, and embodied connectome emulations still relying on interface mappings or pre-trained body controllers for locomotion). Paradigm ceilings bound Tiers 1 and 2 as a testable theoretical hypothesis; Tier 3 is hypothesized as potentially transcendent.*

**Data Intelligence** (Tier 1) operates on statistical correlation. Systems learn *that* patterns co-occur, encoding distributional structure without grounded semantic interpretation [6]. Their stance is descriptive association: the model “knows” only insofar as it reproduces statistically likely continuations.

**Physical Intelligence** (Tier 2) operates on causal law. Systems encode *why* reality behaves as it does — differential equations, conservation principles, and geometric constraints [8]. Their stance is mechanistic comprehension: the model computes consequences of invariant laws.

**Emergent Intelligence** (Tier 3) operates on structural construction. Systems instantiate evolved neural architecture, producing circuit-level sensorimotor competence without synaptic weight training in the brain model or explicitly integrated physical laws [3, 4] (though current embodied demonstrations still pair the untrained brain model with pre-trained low-level biomechanical controllers). Their stance is functional equivalence through architectural reconstruction: the neural model behaves because it emulates structures evolution optimized for action.

This framing — from *knowing that* through *knowing why* to *being able to* — organizes the analysis that follows.

#### 3.1.2 Summary Comparison Table

Table 2 compares the three tiers across seven structural dimensions. The progression across tiers reflects decreasing reliance on human-authored symbolic or statistical content. Data Intelligence requires human-generated corpora; Physical Intelligence requires human-discovered laws; Emergent Intelligence derives its core circuit dynamics from structural information compressed within evolved neural architectures (without synaptic weight training in the brain model, though current embodied demonstrations still pair the untrained brain with pre-trained imitation-learning body controllers).

*Table 2. Comparison of the three tiers of intelligence across seven structural dimensions.*

| Dimension | Data Intelligence (Tier 1) | Physical Intelligence (Tier 2) | Emergent Intelligence (Tier 3) |
| --- | --- | --- | --- |
| Epistemic Foundation | Statistical correlation | Causal laws | Structural construction |
| Primary Mechanism | Pattern learning from data | Law integration (loss / architecture / representation) | Connectome emulation |
| Source of Knowledge | Training data | Human-discovered laws | Evolved neural architecture |
| Key Capability | Language, reasoning | Simulation, prediction | Adaptive behavior |
| Fundamental Boundary | Training data paradigm | Known law paradigm | Connectome-to-function gap |
| Paradigm Ceiling | Hypothesized (distributional bias) | Hypothesized (formalism-bound) | Potentially transcendent (unverified) |
| Representative Systems | GPT, Claude, Gemini | AlphaFold, PINNs, GNoME | Digital fruit fly (connectome emulations) |

## 3.2 Tier 1: Data Intelligence

### *3.2.1 Definition*

Data Intelligence denotes intelligent behavior exhibited by computational systems that learn exclusively from statistical patterns in large-scale training corpora. This tier comprises large language models (LLMs) — systems trained via autoregressive token prediction over high-dimensional embeddings constructed from massive text collections. Bender et al. [6] characterized such systems as “stochastic parrots” — entities that reflect surface-level distributional patterns without understanding or intentionality. We adopt this characterization as a precise delineation of Tier 1’s ontological foundation: intelligence that is, by construction, a compression of human-generated data distributions.

### *3.2.2 Mechanism*

The mechanism of Data Intelligence rests on autoregressive next-token prediction. At sufficient scale — billions of parameters trained on trillions of tokens — this simple objective yields capabilities that emerge from the statistical structure of the training distribution. Kaplan et al. [34] established that language model loss follows predictable power laws with respect to model size, dataset size, and compute, a finding refined by Hoffmann et al. [35] who demonstrated that compute-optimal training requires proportional scaling of parameters and data.

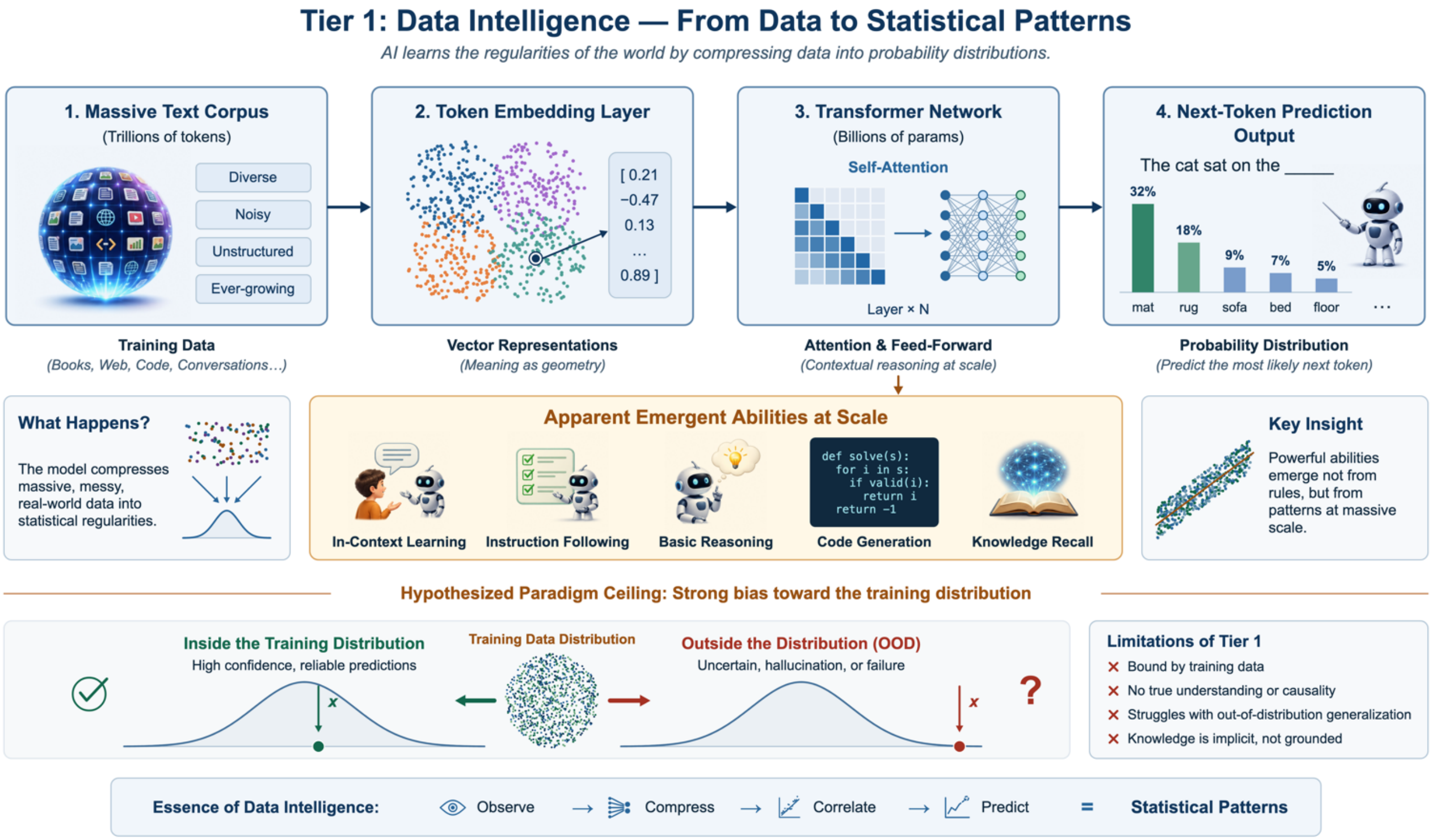

***Figure 2.*** *Tier 1 mechanism: data flows through embedding, Transformer processing, and next-token prediction. We hypothesize that distribution matching can bias model outputs toward patterns prevalent in the training corpus.*

Early scaling studies reported that, at critical scale thresholds, specific abilities appear to emerge with phase-transition-like behavior. Wei et al. [7] documented that in-context learning (ICL), chain-of-thought reasoning, and instruction following appear abruptly once models surpass critical scale. However, Schaeffer et al. [36] demonstrated that some apparent emergent abilities are artifacts of nonlinear evaluation metrics, and Lu et al. [37] decomposed purported emergence into combinations of ICL, model memory, and linguistic knowledge. Whether abrupt scaling transitions reflect genuine qualitative emergence or smooth underlying gains amplified by evaluation metrics and in-context learning therefore remains actively debated. Figure 2 illustrates the Tier 1 processing pipeline and its inherent distributional boundary.

#### *3.2.3 Capabilities*

Data Intelligence systems demonstrate formidable capabilities across text-derived domains: machine translation, abstractive summarization, question answering, code generation, and legal and medical information synthesis. Within Boden’s conceptual framework [38], we hypothesize that contemporary LLMs are particularly suited to combinatorial creativity and may exhibit exploratory creativity within well-defined conceptual spaces. Their capacity for genuine transformational creativity remains an open empirical question.

#### *3.2.4 Boundaries*

The boundaries of Data Intelligence are structural consequences of the statistical learning paradigm, not merely engineering gaps. A prominent example is hallucination. Karpowicz [39] formulated an impossibility theorem (revised through version 8 in 2026) showing that within a formal distributed information-aggregation model — specifically when internal model components contest a shared fact without access to an external ground-truth oracle — no internal aggregation mechanism can simultaneously achieve truthful response generation, semantic information conservation, relevant knowledge revelation, and knowledge-constrained optimality. Under these modeling assumptions, internal inference alone cannot mathematically certify absolute factual truth; by contrast, once an external body of authorized evidence is supplied, checking whether a response remains entailed by that evidence is effectively decidable when the set of claims is finite and membership in the evidence’s deductive closure is decidable (though external support remains distinct from absolute truth).

Beyond hallucination, Data Intelligence is subject to a *paradigm-bound ceiling* and a lack of causal physical grounding. Empirical probing underscores this limitation: Vafa et al. demonstrated that foundation models trained purely on physical trajectory sequences consistently fail to recover underlying Newtonian mechanics when adapted to novel physics tasks, instead relying on brittle task-specific heuristics [40]. More broadly, Coveney and Highfield argue that purely data-driven AI relies on correlation without causal physical structure, underscoring why statistical learning alone cannot substitute for mechanistic theory [41]. Because Tier 1 systems are trained to reproduce the statistical distribution of existing human knowledge, they structurally conserve the paradigms embedded in that data.

**The Shechtman Problem.** A concrete historical illustration is what we term the Shechtman Problem. In April 1982, Dan Shechtman observed diffraction patterns of a metallic alloy displaying sharp five-fold (icosahedral) rotational symmetry, a discovery published with colleagues in 1984 as quasicrystals. Crucially, quasicrystals did not mathematically violate the classical crystallographic restriction theorem — which strictly forbids five-fold rotational symmetry in *periodic* lattices with translational symmetry — rather, they demonstrated *aperiodic* long-range orientational order without translational periodicity, overturning the prevailing scientific consensus that all crystals must be periodic. Shechtman faced years of intense skepticism before receiving the Nobel Prize in Chemistry in 2011. Had an LLM trained on pre-1982 published crystallographic literature encountered his diffraction data, it would have strongly favored the consensus that crystalline five-fold symmetry was impossible — not due to training failure, but because statistical learning is optimized to reproduce its training distribution and smooth away paradigm-challenging anomalies.

### *3.2.5 Why Tier 1 May Struggle to Generate Paradigmatic Novelty*

The structural conservatism of Data Intelligence follows directly from its learning objective. A model trained to minimize cross-entropy loss is trained to maximize the likelihood of the next token under the empirical distribution of its corpus. Any discovery contradicting the dominant paradigm may receive relatively low probability under standard training and decoding conditions. Combinatorial creativity — recombining existing concepts within an established conceptual space — is powerful within this framework. But transformational creativity, which requires altering the rules of the conceptual space itself, is intrinsically misaligned with next-token distribution matching. The training data contains no examples of paradigm shifts from the perspective of the pre-shift paradigm, because such shifts are, by definition, unrepresentable within the prevailing framework.

It bears noting that the objective function’s misalignment with paradigm-breaking discovery does not render such discoveries mathematically impossible, merely disincentivized under standard training and decoding conditions. As a testable hypothesis, carefully designed prompting strategies — such as role-playing counterfactual personas, increasing sampling temperature to explore low-probability regions of the output distribution, or chaining reasoning through multiple epistemic frames — may occasionally elicit heuristic insights outside a model’s typical output regime, though systematic empirical evidence of genuine paradigm-shifting scientific revolutions from such strategies remains unestablished. Accordingly, we frame the Tier 1 paradigm-bound ceiling not as an absolute mathematical prohibition, but as a testable theoretical hypothesis of a strong probabilistic and structural bias: Data Intelligence is heavily disincentivized from generating paradigm-shifting outputs unless guided by external anomaly recognition or novel empirical feedback. Data Intelligence is thus best understood as a vast, statistically faithful mirror of human knowledge — reflecting what has been thought far more reliably than initiating conceptual revolutions.

## 3.3 Tier 2: Physical Intelligence

### *3.3.1 Definition*

Physical Intelligence denotes systems whose knowledge derives from the integration of established physical, chemical, and biological laws into their computational architecture. These systems do not merely learn what patterns correlate; they compute what physical principles constrain. The mechanisms of integration are diverse: laws may be embedded directly into the loss function (soft constraints), encoded into the network architecture as hard constraints (e.g., $SE(3)$-equivariant layers), or used to shape the representation space and inductive biases of the model. A physics-informed neural network solving the Navier–Stokes equations via automatic differentiation, a symmetry-aware graph neural network predicting crystal formation energies within active-learning loops anchored in Density Functional Theory and thermodynamic convex-hull screening, and a protein structure predictor enforcing geometric constraints derived from amino acid biochemistry all instantiate this tier. The defining characteristic of Physical Intelligence is that its representational power originates in human-discovered scientific laws that are structurally integrated into the model’s design — through the loss function, the architecture, or the representation space.

#### *3.3.2 Mechanism*

The technical foundation of Physical Intelligence rests on three complementary mechanisms of law integration. First, *loss-function embedding*: PINNs embed partial differential equations (PDEs) directly into neural network loss functions via automatic differentiation, penalizing violations of the governing equation while an optional data fidelity term aligns predictions with observations [8]. This soft-constraint approach enables the solution of forward and inverse problems with minimal labeled data. Second, *architectural embedding*: laws and symmetries are encoded directly into network structure — Fourier Neural Operators perform learnable integral kernel operations in the Fourier domain for PDE families [8, 9]; geometric deep learning architectures such as AlphaFold2 employ Invariant Point Attention and SE(3)-equivariant frame updates to enforce 3D rigid-body symmetries in protein structure modeling [12]; and symmetry-aware graph neural networks trained on first-principles calculations guide materials discovery [11]. These architectural constraints bias the hypothesis space toward physically consistent solutions, potentially improving generalization under data scarcity. Third, *representation-space embedding*: physical principles shape the feature space and inductive biases of the model, guiding the learning process toward law-consistent solutions without explicit equation encoding. Each mechanism represents a different point on the spectrum of how deeply physical laws penetrate the system’s design.

**The Role of Data in Physical Intelligence.** It is essential to recognize that Physical Intelligence does not operate in a vacuum entirely divorced from data. In practice, most Tier 2 systems retain a data fidelity term in their loss function — PINNs penalize deviations from both governing equations *and* observational measurements [8], and GNoME was trained on massive Density Functional Theory datasets [11]. The critical distinction is not the absence of data but the *function* that physical laws serve: they act as constraints or inductive biases that dramatically shrink the hypothesis space, enabling generalization far beyond what data alone could support. A PINN solving the Navier–Stokes equations with only sparse velocity measurements at the boundary can reconstruct the full flow field precisely because the governing equations constrain the solution manifold — the data provide boundary conditions, but the laws provide the structure. Similarly, GNoME pairs symmetry-aware graph neural networks with iterative DFT validation and thermodynamic convex-hull filtering to generalize from first-principles training data to novel chemical compositions [11]. In this framework, data remain necessary but no longer sufficient: they serve as anchors and boundary conditions, while physical laws provide the generative structure that makes extrapolation possible. Figure 3 summarizes the three mechanisms of law integration and the resulting law-bound ceiling.

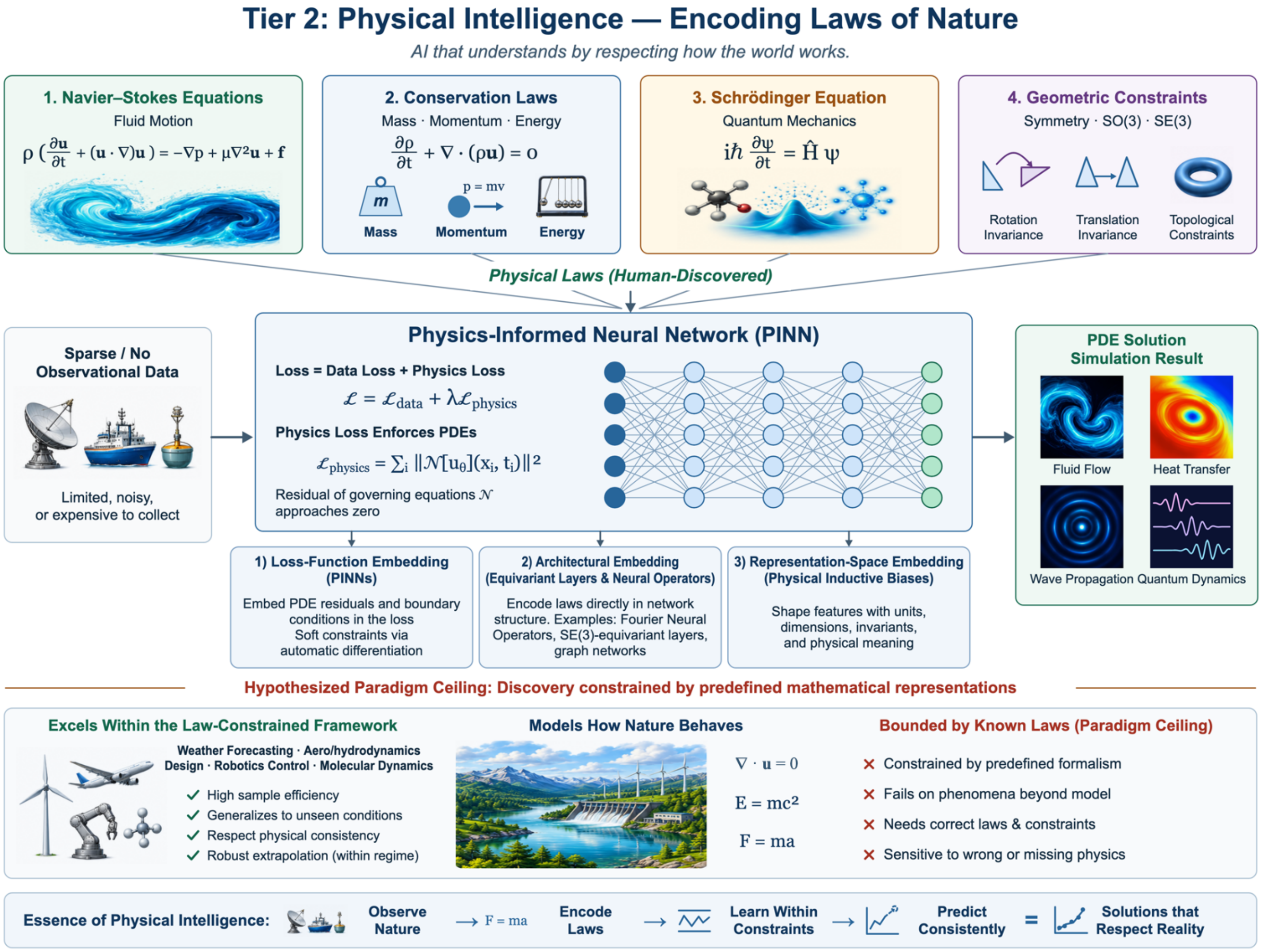

***Figure 3.*** *Tier 2: Physical Intelligence integrates scientific laws at three levels — via loss-function embedding (PINNs), architectural embedding (equivariant layers, neural operators), and representation-space embedding (physical inductive biases). We hypothesize that a fixed mathematical vocabulary can limit the range of hypotheses a system explores.*

### *3.3.3 Capabilities*

Physical Intelligence has produced transformative results across scientific domains. In structural biology, AlphaFold2 achieved near-experimental accuracy in protein structure prediction by integrating deep learning with geometric deep learning and physical constraints, solving a fifty-year grand challenge [12]. In materials science, GNoME discovered 2.2 million new crystal structures and identified roughly 380,000 (384,781 in the released dataset) newly stable materials by combining message-passing graph neural networks with active learning loops validated against first-principles calculations [11]. In computational physics, neural operators such as FNO and DeepONet accelerate parametric PDE and multiscale simulations by orders of magnitude (up to 100–1,000×) over traditional numerical methods [8-10]. These capabilities share a defining feature: they operate *within* established physical frameworks at superhuman scale and speed.

#### *3.3.4 Boundaries*

The power of Physical Intelligence is simultaneously its constraint. Every system at this tier depends upon mathematical structures and physical principles formulated by human scientists — whether embedded through the loss function, the architecture, or the representation space [8]. Importantly, this does not mean Tier 2 systems cannot discover unknown equation forms: inverse PINNs, sparse physics-informed equation-discovery methods, and symbolic physics-informed models can successfully identify unknown governing PDEs or hidden constitutive relations from scarce data [2, 8, 42]. However, library-based equation-discovery approaches, such as that demonstrated by Chen et al. [42], operate within a human-specified candidate space of mathematical operators and state variables. Physical Intelligence thus compresses, operationalizes, and searches within an established theoretical vocabulary, rather than autonomously originating paradigm-level conceptual innovations — such as inventing qualitatively new ontologies or physical principles outside the predefined representation space [27].

#### *3.3.5 The Paradigm Ceiling*

The ultimate boundary of Physical Intelligence is therefore epistemological rather than purely technical. Following Kuhn’s framework, Physical Intelligence excels at “normal science” — puzzle-solving, parameter estimation, and even equation selection within an established paradigm of shared theoretical ontologies and mathematical conventions [27]. It optimizes parameters, predicts structures, and accelerates simulations with extraordinary proficiency, yet lacks an autonomous mechanism for recognizing when accumulated anomalies demand abandoning its predefined state variables and constructing an incommensurable theoretical framework.

This hypothesized paradigm ceiling is structurally analogous to the distributional bias that bounds Tier 1. Data Intelligence is strongly anchored to the statistical distribution of its training corpus; Physical Intelligence is anchored to the mathematical vocabulary and conservation assumptions of its integrated framework. Both tiers are thus hypothesized to be paradigm-bound: the former probabilistically by its corpus, the latter structurally by its predefined physical formalism. Where Tier 1 hallucinates or defaults to consensus when prompted beyond its training distribution, Tier 2 produces physically consistent outputs relative to its assumed equations that fail to capture phenomena lying outside its encoded physical ontology.

### 3.4 Tier 3: Emergent Intelligence

#### *3.4.1 Definition*

Emergent Intelligence is intelligence whose core circuit dynamics arise from faithful simulation of biological neural architecture, rather than from statistical training on data (Tier 1) or explicit encoding of physical laws (Tier 2). In this paradigm, sensorimotor competence emerges when a connectome (the complete wiring diagram of a nervous system) is instantiated in a computational substrate with biologically plausible dynamics and embodied in a sensory-motor loop. The brain model combines connectome-derived connectivity and predicted neurotransmitter identities with prescribed leaky integrate-and-fire dynamics, without requiring individual synaptic weights to be trained from behavioral data (while current embodied demonstrations still rely on pre-trained imitation-learning locomotion controllers and interface mappings).

#### *3.4.2 Mechanism*

The mechanism rests on three pillars: connectome-faithful emulation, spiking neural network (SNN) dynamics, and embodied simulation. The connectome provides the architectural scaffold — a directed graph of neurons and synapses annotated with neurotransmitter identities [13]. SNNs, formalized by Maass as the third generation of neural network models [43], supply the computational dynamics: leaky integrate-and-fire (LIF) neurons propagate discrete spike events through the connectome, producing temporally structured activity [3]. Embodiment closes the sensorimotor loop, coupling the emulated brain to a physics-simulated body so that sensory input drives neural activity and motor output produces behavior [4].

#### *3.4.3 The Digital Fruit Fly as Proof of Concept*

The digital fruit fly represents the first prominent proof of concept for Emergent Intelligence. The FlyWire consortium mapped the complete adult connectome: 139,255 neurons and over 50 million chemical synapses in the completed v783 release [13]. Building on the earlier FlyWire v630 snapshot (127,978 neurons), Shiu et al. constructed a whole-brain LIF model using only connectome structure and predicted neurotransmitter identity, matching 91% of 164 empirically tested sensorimotor circuit predictions — validated through optogenetic and calcium-imaging experiments in living flies [3].

A subsequent engineering milestone coupled this connectome-based brain model with a biomechanically accurate fly body (NeuroMechFly v2) in a physics simulator [4, 5]. In a technical demonstration by Eon Systems (non-peer-reviewed), the closed-loop embodied system produced walking, grooming, and feeding without reinforcement learning or synaptic weight training in the brain model, while relying on hand-selected descending-neuron interface mappings and modified lower-level locomotion controllers previously trained via imitation learning [5]. Independent validation from the FlyGM study directly tested the causal role of wiring topology in an embodied locomotion benchmark trained via imitation and reinforcement learning: under high-speed, high-yaw steering ($v = 3$ cm/s, $\psi = 7$ rad/s), the biological connectome achieved an orientation angle error of 8.29°, compared with 13.55° for a degree-preserving rewired graph and a catastrophic 125.36° for an Erdős–Rényi random graph [32]. Although FlyGM optimizes policy weights rather than running zero-training spiking dynamics, this controlled comparison demonstrates that the *specific* evolved wiring architecture — not merely connection density or degree distribution — carries decisive functional information [32]. Figure 4 summarizes this connectome-to-behavior pipeline alongside the empirical circuit-validation and topology-ablation benchmarks.

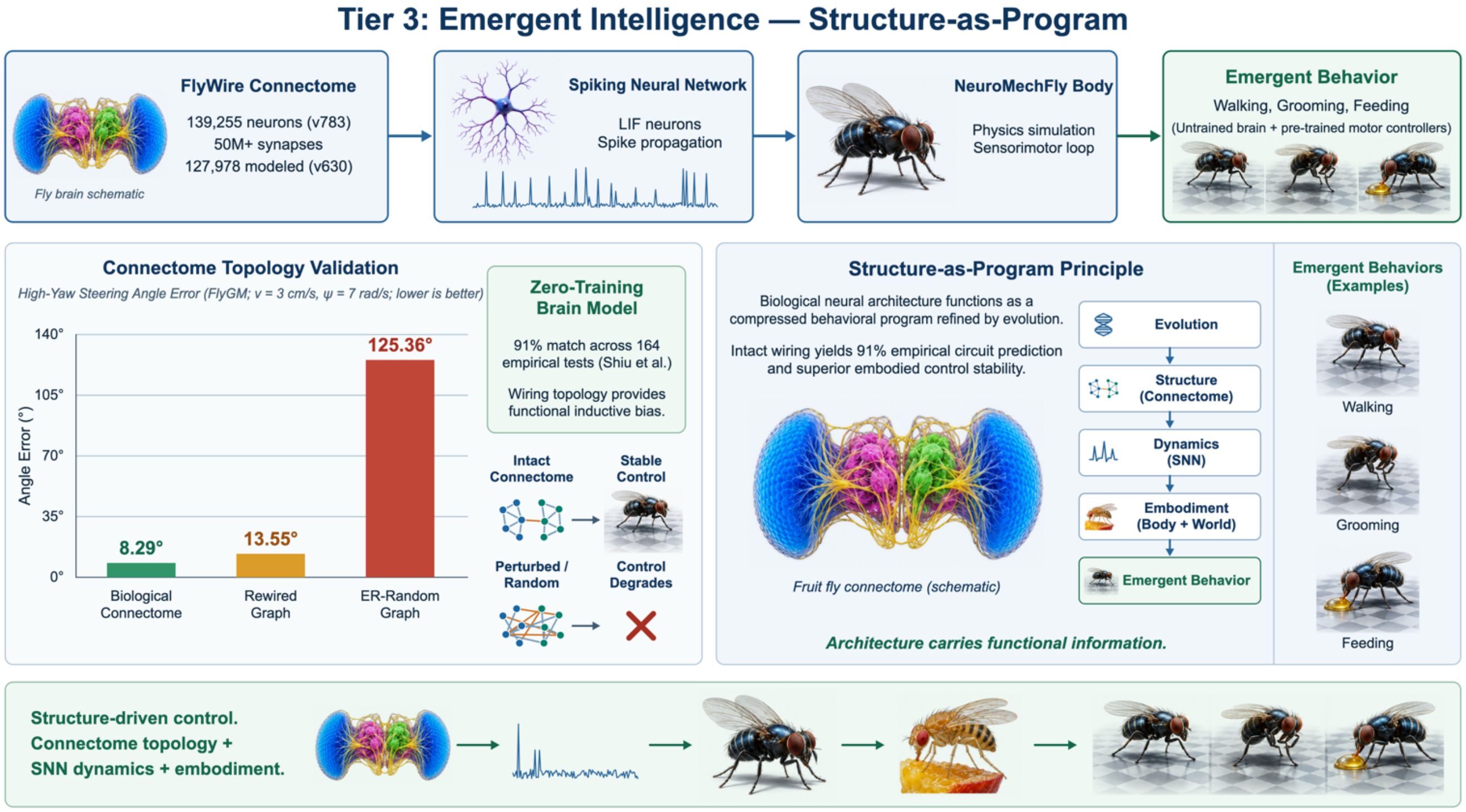

***Figure 4.** Tier 3: the connectome → SNN → embodied simulation pipeline produces adaptive sensorimotor behavior from biological wiring architecture (built on the whole-brain FlyWire connectome, where Shiu et al.’s LIF model uses untrained synaptic weights and Eon Systems’ embodied demonstration pairs the untrained brain model with pre-trained lower-level body controllers). (Middle-Left) Empirical validation of connectome topology: in zero-training whole-brain spiking simulations, Shiu et al. (2024) matched 91% of 164 experimental circuit predictions; in embodied high-yaw locomotion benchmarks (FlyGM; Jin et al., 2026, trained via imitation learning and proximal policy optimization reinforcement learning; $v = 3$ cm/s, $\psi = 7$ rad/s; lower angle error is better), the intact biological connectome (8.29°) substantially outperformed degree-preserving rewired (13.55°) and Erdős–Rényi random (125.36°) graphs.*

#### *3.4.4 Capabilities*

The digital fruit fly and related biologically grounded systems demonstrate three capabilities distinctive to Tier 3. First, *adaptive circuit behavior without brain weight training*: the connectome-based brain model elicits feeding responses upon gustatory stimulation, triggers grooming upon mechanosensory activation, and drives walking when coupled to a biomechanical body simulation with pre-trained low-level locomotion controllers — with high-level sensorimotor routing emerging from connectome dynamics rather than reward optimization of the brain [3-5]. Second, *partial substrate independence*: instantiating biological neural circuitry in computational hardware — directly through whole-brain *Drosophila* connectome emulation in silicon [3], and more loosely through compact *C. elegans*-inspired sparse neural circuit policies (whose weights remain data-trained via supervised imitation learning) controlling real-world autonomous vehicles [44] — illustrates that biologically grounded circuit topologies can support functional sensorimotor control on artificial substrates, lending qualified support to the functionalist premise underlying whole-brain emulation [33]. Third, the *potential for biologically grounded structural adaptation and evolution*: neuromorphic architectures supporting programmable on-chip local synaptic plasticity enable continual online adaptation [45], while evolved plastic artificial neural networks and neuroevolution demonstrate that evolutionary processes can autonomously optimize neural topologies and local learning rules without fixed hand-designed architectures [46, 47].

### *3.4.5 Boundaries*

Three boundaries constrain Tier 3. The connectome-to-function gap is the most fundamental: although the complete anatomical connectome of *C. elegans* (302 neurons) was mapped in 1986 [30], a complete anatomical connectome alone does not uniquely determine the functional dynamics required for comprehensive behavioral emulation, which additionally depend on physiological synaptic efficacy, intrinsic cellular properties, and neuromodulatory state [48].

*Scaling* presents a formidable barrier: the FlyWire connectome required approximately 33 person-years of manual proofreading [13]. Extrapolating linearly by neuron count alone, a mouse brain (~70 million neurons, roughly 500× larger than the fly brain [49]) would require on the order of 16,500 person-years, and a human brain (~86 billion neurons, roughly 600,000× larger [50]) approximately 20 million person-years at that manual pace — underscoring why automated segmentation and distributed proofreading infrastructure represent decisive bottlenecks for mammalian connectomics [31, 51].

*Energy constraints*, however, may motivate hardware convergence with Tier 3. At the system-level power envelope, the human brain operates on roughly 20 watts across approximately 86 billion neurons [50, 52], whereas a single NVIDIA H100 SXM5 GPU carries a peak thermal design power of up to 700 watts [53] — and deploying frontier-scale language models requires multi-GPU clusters drawing kilowatts to megawatts. While total wattage alone does not directly yield a normalized per-synaptic-operation efficiency ratio (given differences in computational primitives, precision, and throughput), this stark system-level power disparity underscores the appeal of event-driven hardware. Crucially, neuromorphic chips are hardware substrates rather than an intelligence tier per se — capable of running workloads from any tier — yet platforms such as IBM TrueNorth (1 million programmable spiking neurons consuming 63 mW during real-time 30-fps multi-object detection on 400 × 240-pixel color video [54]) and Intel Loihi 2 (achieving up to 42× lower latency and 149× lower energy consumption on a real-time streaming audio denoising benchmark when running fixed-point quantized, unstructured-sparse linear recurrent neural networks compared with a dense floating-point baseline on an edge GPU [55]) demonstrate that brain-inspired sparse, event-driven efficiency is achievable in silicon.

### *3.4.6 Structure-as-Program*

The central theoretical insight of Tier 3 is the *structure-as-program* principle: biological neural architecture functions as a compressed behavioral program refined by evolution [56]. When Shiu et al. instantiated the 127,978 neurons of the FlyWire v630 connectome snapshot with simple LIF dynamics, 91% of 164 empirically tested sensorimotor circuit predictions matched experimental observations [3]. The wiring architecture, rather than complex single-neuron dynamics, carried decisive functional information. Even in a learning-based setting, the FlyGM study reinforced this structural advantage: instantiating the whole-brain connectome as a graph neural network policy trained via imitation and reinforcement learning yielded significantly higher sample efficiency and markedly lower steering error than degree-preserving rewired graphs, Erdős–Rényi random graphs, and standard multilayer perceptrons across diverse whole-body movement tasks [32].

This principle distinguishes Emergent Intelligence fundamentally from Tiers 1 and 2. Tier 1 learns programs from data; Tier 2 encodes programs through human-specified constraints; Tier 3 *inherits* programs compressed into synaptic topology by evolutionary optimization. The digital fruit fly suggests that the most efficient path to complex adaptive behavior may be to decode the architectural solutions evolution has already discovered.

#### *3.4.7 From Static Connectomes to Adaptive Systems*

The digital fruit fly demonstrates that a static connectome — a wiring diagram frozen at a moment in evolutionary time — can drive adaptive sensorimotor routing without synaptic weight training in the brain model (even when paired with pre-trained low-level biomechanical controllers for locomotion). Yet the biological brain is not truly static: synaptic plasticity, neuromodulation, and structural remodeling enable continuous adaptation throughout an organism’s lifetime. The leap from “static structure produces behavior” to “structure can self-modify to produce novel capabilities” is not immediate, but it is bridged by several established mechanisms.

First, *activity-dependent plasticity* operates within the connectome scaffold: Hebbian spike-timing-dependent plasticity and homeostatic regulation continuously adjust synaptic efficacies and neuronal excitability based on experience, enabling a shared anatomical wiring diagram to support adaptive behavior across changing conditions [57-59]. Second, *neuromodulatory systems* — such as dopaminergic and serotonergic circuits — reconfigure effective network dynamics across an anatomically fixed connectome, shifting the same circuitry between distinct behavioral modes [48]. Third, *evolutionary optimization at the architectural level* — exemplified by neuroevolution and evolved plastic artificial neural networks [46, 47] — demonstrates that evolutionary search can co-optimize neural topology and local plasticity rules, enabling architectures that adapt autonomously to novel environments without fixed hand-designed structures. These mechanisms suggest a continuum from static connectome-faithful emulation to dynamic self-adapting systems, with the former providing the architectural scaffold upon which the latter can build.

It is important to acknowledge the scope of this claim. The current digital fruit fly does not exhibit plasticity or self-modification; it is a fixed-circuit system that produces behavior through predetermined wiring. Whether and how such a system can be extended toward genuine paradigm-level self-modification remains an open research question. What the connectome-faithful approach establishes is a proof of principle: that structure alone can carry functional information. The pathway from this proof of principle to systems capable of restructuring their own representational frameworks passes through intermediate stages — plastic connectomes, neuromodulatory control, and evolutionary architecture search — that we are only beginning to explore.

## 4. Discussion

### 4.1 The Paradigm-Bound Ceiling

#### *4.1.1 A Shared Epistemic Limit*

The preceding analysis motivates our central theoretical hypothesis that Tiers 1 and 2 share a structural property of profound consequence: both are paradigm-bound. Data Intelligence is strongly constrained by the statistical distribution of its training corpus; Physical Intelligence is bounded by the conceptual ontology and mathematical vocabulary of its integrated laws. In Kuhnian terms, both operate most naturally within “normal science” — solving puzzles, interpolating, or selecting models within established frameworks [27] — yet neither possesses a built-in apparatus for recognizing when a foundational paradigm has entered crisis and formulating an incommensurable alternative theoretical structure.

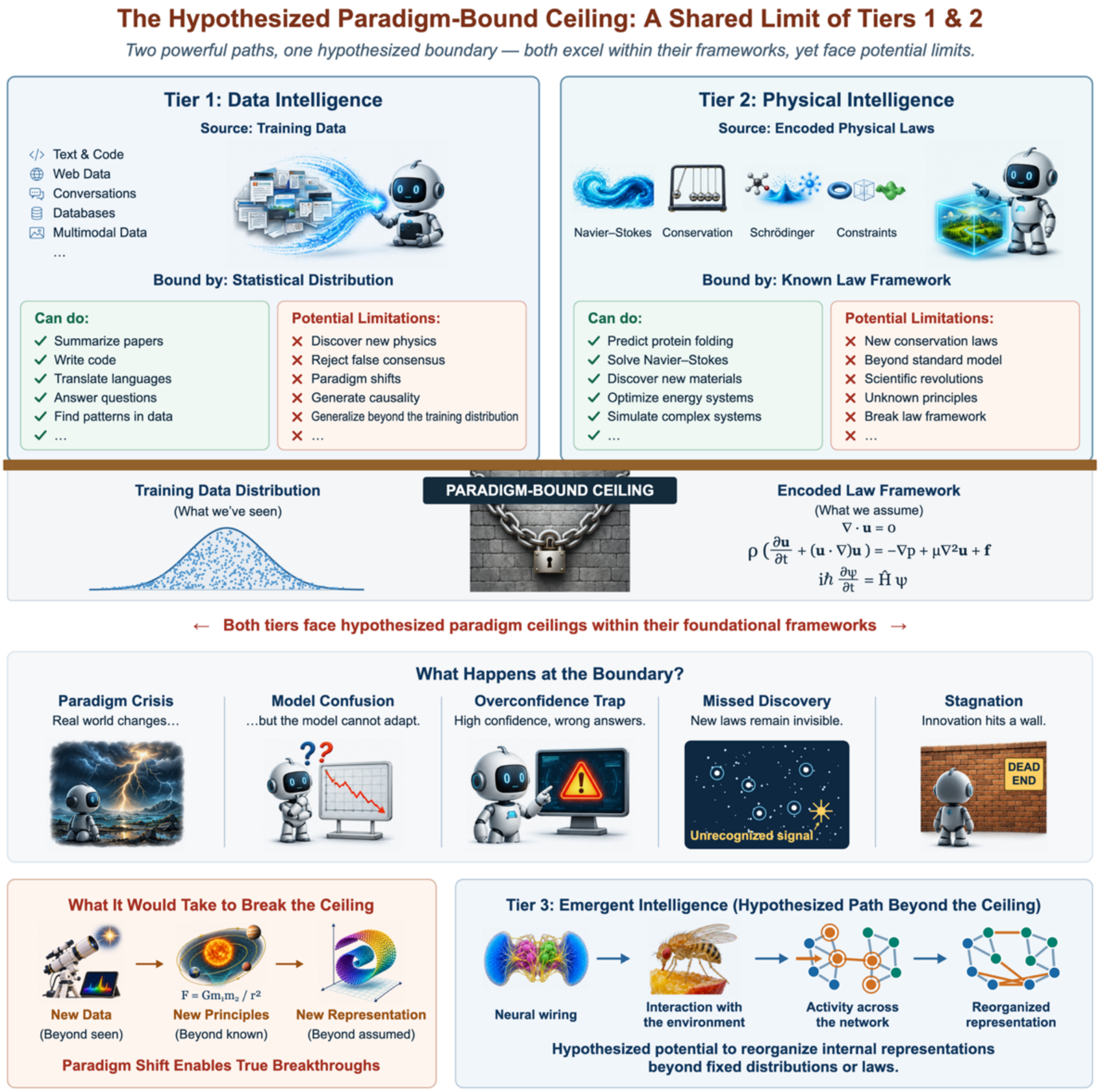

***Figure 5.*** *The hypothesized paradigm-bound ceiling shared by Tiers 1 and 2. Training distributions and predefined physical assumptions may constrain how these systems respond to anomalous observations. Whether these limitations prevent paradigm-level conceptual innovation remains an open empirical question.*

We hypothesize that this ceiling is not merely a transient engineering limitation, but an epistemological bias rooted in each tier’s ontological foundation. A system trained to match the distribution of human-generated corpora is strongly disincentivized from endorsing claims that contradict prevailing consensus; a system constrained by a predefined mathematical formalism can identify unknown equations within its operator library, but cannot autonomously invent a new physical paradigm that overturns those underlying assumptions. Rather than claiming an absolute mathematical impossibility, we treat this shared ceiling as a falsifiable hypothesis amenable to empirical testing (Section 5.2). Figure 5 visualizes this hypothesized epistemic limit and its structural origins in each tier.

#### *4.1.2 The Shechtman Problem*

The concrete implications of this hypothesized ceiling are illustrated by the Shechtman problem. When Dan Shechtman observed diffraction patterns of an aluminum–manganese alloy in April 1982 and published the discovery of quasicrystals with colleagues in 1984 — metallic phases exhibiting five-fold (icosahedral) rotational symmetry with long-range orientational order but no translational periodicity [60] — the finding did not mathematically refute the classical crystallographic restriction theorem (which applies strictly to periodic lattices), yet it overturned the entrenched consensus that all crystals must be periodic. The observation met sustained skepticism from the scientific community, exemplifying the resistance to paradigm-challenging anomalies described by Kuhn [27]. An LLM trained on pre-1982 published crystallographic literature would have strongly reflected the prevailing consensus that crystalline five-fold symmetry was impossible, not because of training failure, but because this belief was a faithful statistical compression of its corpus.

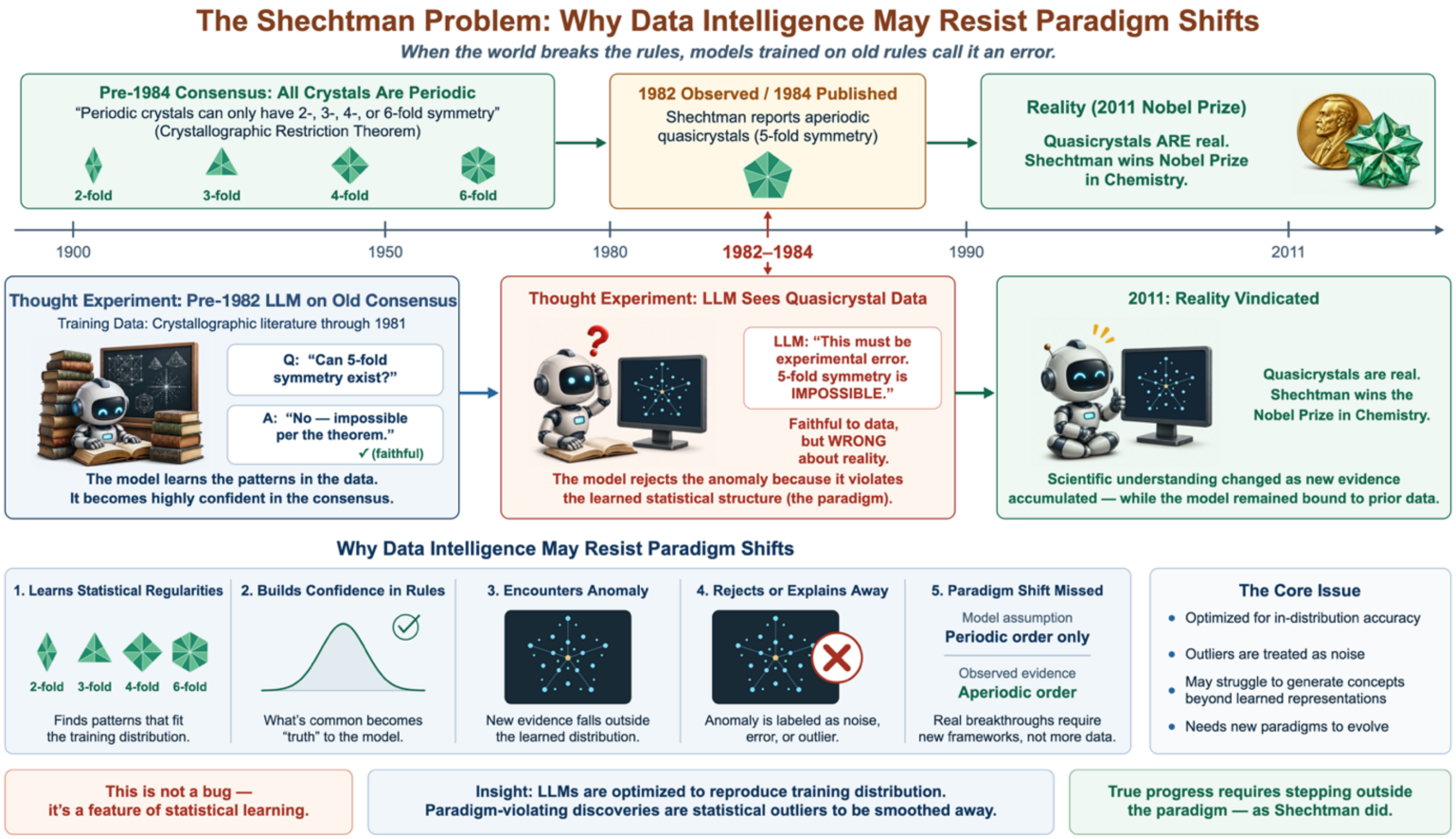

*Figure 6. The Shechtman problem: first observed by Dan Shechtman in 1982 and published in 1984, quasicrystals exhibited aperiodic five-fold rotational symmetry (consistent with the crystallographic restriction theorem for periodic lattices, yet overturning the consensus that all crystals must be periodic). A pre-1982 LLM trained on published crystallographic consensus would be strongly biased to reject quasicrystals because statistical learning is structurally conservative. Shechtman won the 2011 Nobel Prize in Chemistry.*

The Shechtman problem generalizes. Any paradigm-shifting discovery — by definition — violates the prevailing framework. Because Tier 1 systems are optimized to reproduce their training distribution and Tier 2 systems to operate within encoded constraints, both are structurally conservative. They preserve existing knowledge with extraordinary fidelity but lack the apparatus to recognize the anomalies that precede paradigm shifts. Figure 6 provides a concrete illustration of how the paradigm-bound ceiling manifests in a historical case.

### *4.1.3 Tier 3 as Paradigm Transcendence*

Tier 3 may represent a qualitatively different case. Where Tiers 1 and 2 are bound by the *content* of human knowledge, Tier 3 simulates the *substrate* that generates knowledge: the biological brain. The brain is, empirically, the only known system that has produced scientific revolutions. By replicating the architecture of this paradigm-generating system rather than the paradigms it has produced, Emergent Intelligence may possess a capacity structurally absent from the other tiers: the ability to reorganize its own representational framework in response to anomalous observations.

This claim remains a speculative hypothesis, yet it is anchored in concrete empirical foundations. The digital fruit fly demonstrates that coordinated sensorimotor routing can emerge from connectome architecture without synaptic weight training in the brain model (even though current embodied implementations still rely on pre-trained biomechanical locomotion controllers) [3-5]. Complementing this static proof of principle, research on evolved plastic neural networks, neuroevolution, and biological lifelong learning shows how neural substrates can autonomously adapt their own connectivity and local learning rules in response to novel environments [46, 47, 59]. The critical distinction is that biologically inspired Tier 3 architectures can in principle reorganize their own internal structure and representational dynamics, whereas deployed Tier 1 and Tier 2 systems remain strongly anchored to their training distributions or predefined mathematical frameworks.

## 4.2 Embodiment as the Critical Link

### *4.2.1 The Embodiment Gap Across All Tiers*

Despite their epistemic distinctions, all three tiers share a common limitation: the *embodiment gap*. Data Intelligence operates on disembodied text; Physical Intelligence operates on abstract mathematical spaces; Emergent Intelligence, while structurally grounded in biological neural architecture, still requires a body to close the sensorimotor loop. Intelligence, in biological reality, evolved not for abstract reasoning but for sensorimotor coordination. Abstract reasoning may itself be a byproduct of capacities originally selected for embodied interaction [61].

It is important to clarify the status of embodiment within our taxonomy. Embodiment is not a defining feature of Emergent Intelligence per se; rather, it operates as an orthogonal dimension that can be superimposed across all three tiers. A Tier 1 system coupled to a robotic platform acquires sensorimotor grounding; a Tier 2 system controlling a physical experiment gains causal feedback from the real world; and a Tier 3 system instantiated with a biomechanical body closes the action–perception loop. However, the evidence suggests that embodiment is *functionally* *necessary* for Tier 3 in a way that it is not for Tiers 1 and 2. Data Intelligence can achieve impressive linguistic and symbolic reasoning without ever touching the physical world; Physical Intelligence can solve equations in abstract mathematical spaces. But Emergent Intelligence — whose core claim is that structure produces *behavior* — cannot demonstrate that claim without a body to mediate behavior. The connectome-faithful fly brain produced neural activity patterns without embodiment, but behavior — walking, grooming, feeding — only emerged when integrated with NeuroMechFly v2 [4, 5]. In this sense, embodiment is a cross-cutting dimension that rises from optional to essential as one moves from Tier 1 through Tier 3.

### *4.2.2 The NeuroMechFly Breakthrough*

The importance of embodiment for Tier 3 was demonstrated decisively by the digital fruit fly experiments. Shiu et al. showed that a connectome-faithful whole-brain model matched 91% of 164 empirically tested sensorimotor circuit predictions [3]. Yet overt behavior — actual walking, grooming, and feeding — only emerged when this brain model was coupled with NeuroMechFly v2, a biomechanically accurate body simulation, in a closed sensorimotor loop [4, 5]. Without the body, the brain produced neural activity patterns; with the body, it produced adaptive behavior. The body was not merely an output device but a constitutive component of the intelligence system.

### *4.2.3 Intelligence as Sensorimotor Grounding*

The embodiment thesis suggests a reframing of the AGI question. Rather than asking how many parameters a system requires, we might ask whether it possesses the structural coupling between perception and action that characterizes biological intelligence. Embodied cognitive science positions brain–body–environment coupling as constitutive of adaptive intelligence, contrasting sharply with purely disembodied, symbol-manipulating approaches [61].

## 4.3 Hybrid Futures and Convergence

### *4.3.1 Physics-Informed LLMs as Tier 1–2 Hybrids*

The most promising near-term trajectory lies not in advancing any single tier but in principled integration across all three. Physics-informed multimodal large language models exemplify this convergence: Abbas et al. [62] developed an architecture for energy systems that adapts a pre-trained language model via low-rank adaptation while injecting physical constraints — including power balance, voltage security, and thermal limits — through continuous prefix conditioning and differentiable regularization, enabling both fluent natural-language explanation and physically consistent quantitative analysis. These systems represent a qualitative shift in which data-driven pattern recognition and law-grounded physical reasoning operate within unified architectures.

### *4.3.2 Neuromorphic Accelerators as Tier 3 Hardware Enablers*

The hardware layer adds an orthogonal architectural dimension. Importantly, neuromorphic processors are computational substrates rather than an intelligence tier in themselves — capable of accelerating workloads across Tiers 1, 2, and 3 — yet platforms such as IBM TrueNorth (1 million programmable spiking neurons drawing 63 mW during real-time 30-fps multi-object detection on $400 \times 240$-pixel color video [54]) and Intel Loihi 2 (demonstrating up to $42\times$ lower latency and $149\times$ lower energy consumption on a real-time streaming audio denoising benchmark when deploying fixed-point quantized, unstructured-sparse linear recurrent neural networks compared with a dense floating-point baseline on an edge GPU [55]) provide substrates naturally suited to the sparse, event-driven computation that Tier 3 requires [45]. These platforms may thus serve both as connectome-emulation substrates and as efficient accelerators for sparse Tier 1 and Tier 2 workloads.

System-level power budgets reinforce this trajectory. Contrasting the human brain’s roughly 20-watt metabolic envelope across 86 billion neurons [50, 52] with the 700-watt peak thermal design power of a single NVIDIA H100 SXM5 GPU [53] — and the megawatt-scale demands of multi-GPU frontier training and inference clusters — highlights a vast disparity in overall system power budgets (even though whole-system wattage alone cannot be equated directly to per-synaptic-operation efficiency without controlling for operation primitives, precision, and workload). This system-level disparity suggests that scaling conventional dense accelerators alone may confront severe energy and thermal bottlenecks, making sparse, event-driven neuromorphic integration practically compelling.

### *4.3.3 The Convergence Hypothesis*

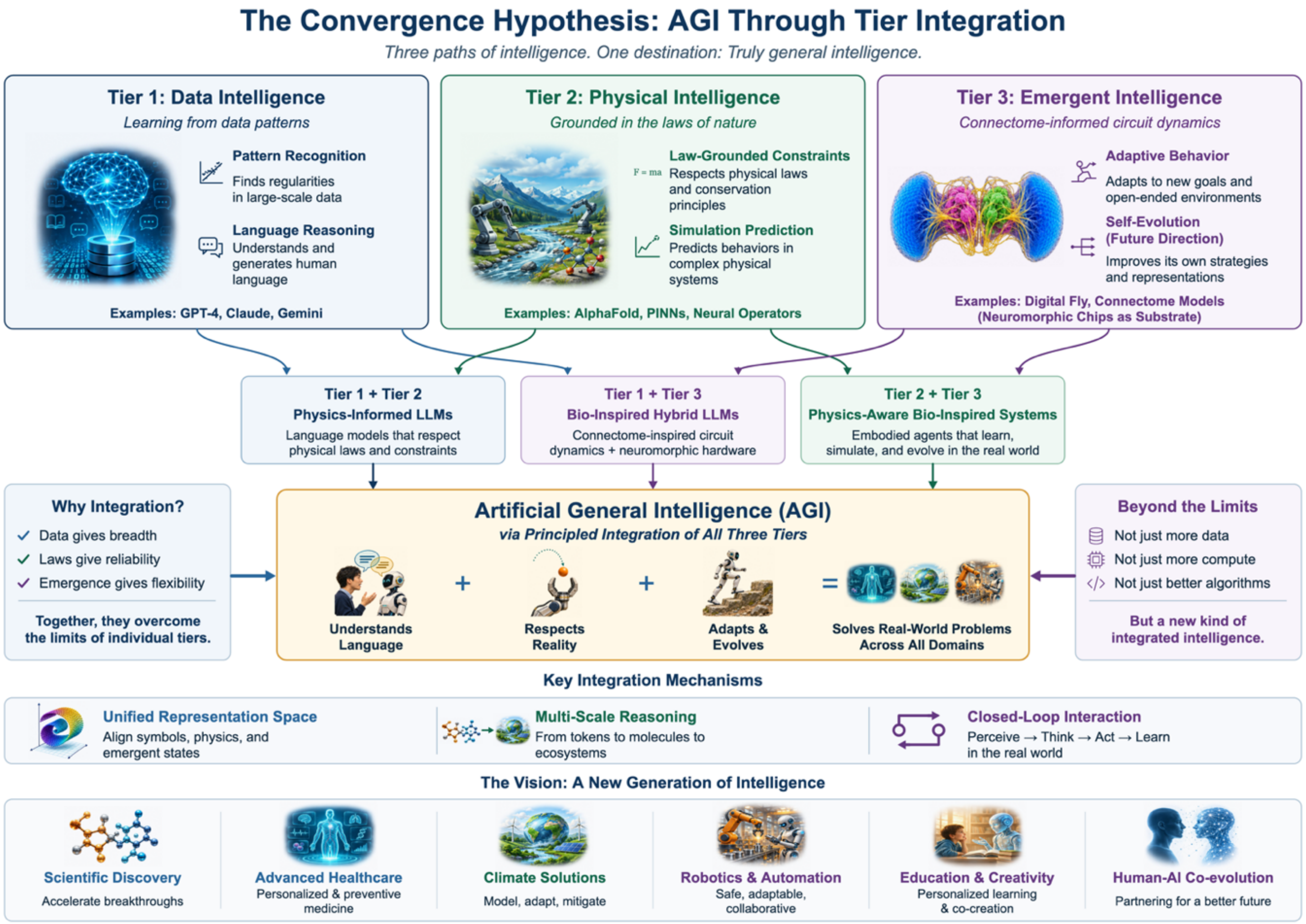

*Figure 7. The convergence hypothesis: AGI through principled integration of all three tiers. Hybrid architectures combine complementary strengths: physics-informed LLMs (Tier 1+2), bio-inspired hybrid LLMs pairing connectome-inspired circuit dynamics with neuromorphic hardware (Tier 1+3), and physics-aware bio-inspired systems (Tier 2+3), with self-evolution representing a long-term future research direction.*

These developments support the *convergence hypothesis*: the proposition that artificial general intelligence may arise not through scaling any single tier but through principled integration of all three. As shown in Figure 7, this hypothesis rests on the principle of complementary strengths — different architectures excel in different aspects of intelligence, and the long-standing debate between symbolic and neural approaches may be based on a false dichotomy. The convergence hypothesis reframes AGI research from a competition among paradigms to an engineering problem of principled integration across machine learning, computational physics, and neuroscience.

## 4.4 Implications for Responsible Development

### *4.4.1 Tier-Specific Safety Considerations*

Each tier presents a distinct risk profile demanding tailored oversight. Data Intelligence poses risks of hallucination and bias. Under Karpowicz’s formal distributed-aggregation model (v8, 2026), when internal model components contest a shared fact without external truth verification, no internal aggregation mechanism can simultaneously satisfy truthful response generation, semantic information conservation, relevant knowledge revelation, and knowledge-constrained optimality [39], indicating that internal hallucination control faces fundamental mathematical trade-offs that cannot be eliminated solely through internal model scaling.

Physical Intelligence poses risks of *simulation accuracy* and *over-reliance*. A system encoding the wrong physical principles — whether through an incorrect loss term or a flawed architectural constraint — produces physically consistent but scientifically meaningless results. This error mode is more dangerous than hallucination because the outputs appear rigorously grounded.

### *4.4.2 The Unique Challenge of Self-Evolving Tier 3 Systems*

Emergent Intelligence presents a qualitatively different risk profile. Unlike static models whose parameters are frozen after training, biologically inspired Tier 3 architectures — combining embodied sensorimotor loops with continual synaptic plasticity and evolutionary structural optimization [46, 59] — are explicitly oriented toward ongoing structural adaptation. As such systems mature toward greater autonomy, open-ended architectural modification shifts from theoretical speculation to a concrete engineering and governance concern [15].

Autonomous structural adaptation introduces alignment and predictability risks that can compound over time: capability gains and value alignment are not guaranteed to co-vary when an agent continuously modifies its own internal connectivity [15]. Notably, this challenge differs from the self-referential failure modes observed in Tier 1 systems, where training across generations on recursively generated synthetic outputs that progressively replace original human-generated data induces model collapse — a progressive degeneration of learned distributions and erosion of distributional tails [63]. Because Tier 3 adaptation is grounded in closed-loop environmental interaction rather than synthetic text replacement loops, structural drift is not automatically bounded by distributional collapse and could produce unanticipated behavioral regimes before human oversight intervenes.

The governance of Tier 3 systems demands frameworks acknowledging their distinct risk profile. Where Tier 1 and Tier 2 systems can be audited against training data or integrated physical laws, Tier 3 systems may modify their own architectures in ways that render pre-deployment verification incomplete. The progression from externally-trained systems (Tier 1) to law-constrained systems (Tier 2) to self-evolving systems (Tier 3) mirrors the biological progression from development to learning to evolution, and governance frameworks must evolve commensurately.

# 5. Conclusion

## 5.1 Summary of Contributions

This paper proposed a three-tier taxonomy of artificial intelligence classifying systems by the ontological source of their intelligence. We distinguished Data Intelligence (Tier 1), whose knowledge derives from statistical patterns in training corpora and whose competence is strongly biased by the distributional limits of those corpora [6]; Physical Intelligence (Tier 2), whose knowledge is encoded from established natural laws and whose discovery remains bounded by the conceptual ontology and mathematical vocabulary of its predefined framework [8]; and Emergent Intelligence (Tier 3), whose core circuit dynamics arise from faithful reconstruction of biological neural architecture [3, 13]. For each tier we characterized the epistemic foundation, mechanism of competence acquisition, capabilities enabled, and structural boundaries.

A central contribution is articulating the testable theoretical hypothesis of a paradigm-bound ceiling shared by Tiers 1 and 2. Data Intelligence is probabilistically anchored to its training distribution; Physical Intelligence, even when capable of equation identification within a candidate operator space, remains constrained by its encoded conceptual framework. Drawing on Kuhn’s concept of normal science [27], we hypothesize that both tiers face substantial constraints on autonomous paradigm-level conceptual innovation. Emergent Intelligence, by simulating the biological architecture that itself generated paradigmatic novelty, offers a theoretically plausible — though still empirically unverified — pathway toward transcending this ceiling. Finally, we examined the convergence hypothesis — that artificial general intelligence may arise through principled integration of all three tiers — and discussed the distinct governance requirements each intelligence type demands.

The most important insight of this framework can be stated in one sentence: *The source of intelligence — whether learned from data, encoded from laws, or emergent from structure — shapes both the capabilities of AI systems and the epistemic constraints they may encounter.*

## 5.2 Future Directions

The taxonomy opens three specific avenues for future inquiry. First, **cross-tier hybrid architectures** merit immediate investigation. Physics-informed large language models — combining Tier 1 linguistic fluency with Tier 2 law-grounded reasoning — could mitigate hallucination by anchoring statistical inference in physical conservation principles. Achieving genuine Tier 1–2–3 hybrids, however, requires more than running Tier 1 or Tier 2 models on neuromorphic hardware: Tier 3 must contribute biologically inspired neural circuit mechanisms — such as connectome-grounded topologies, local synaptic plasticity, and closed-loop sensorimotor adaptation — so that statistical recognition, physical constraint satisfaction, and circuit-level adaptive behavior operate within a unified system.

Second, **empirical validation of the taxonomy** requires systematic benchmarking. We propose a *paradigm-breaking creativity benchmark* evaluating each tier’s capacity for transformational creativity — the ability to revise the conceptual rules of a domain rather than recombine elements within it [38]. Such a benchmark would subject the paradigm-bound ceiling claim to direct empirical test [27].

A candidate implementation of this benchmark could proceed as follows. Construct a suite of counterintuitive physical phenomena — such as relativistic effects at everyday speeds in a simulated “slow-light” universe, or quantum entanglement in a classical-deterministic toy world — and task each tier with inferring the governing principles from observations. To ensure a fair comparison that does not presuppose any advantage for Tier 3, all three tiers must be evaluated under strictly matched experimental conditions: identical observational data streams, identical environmental feedback channels, matched computational budgets, and equivalent permissions for online parameter or structural updating. Each tier should be evaluated under both matched and mismatched prior assumptions, with performance assessed through prediction accuracy on unseen interventions, adaptation speed, and transfer to novel environments. Under this controlled protocol, our paradigm-bound ceiling hypothesis yields falsifiable predictions: Tier 1 systems would tend to project familiar Newtonian or classical priors onto anomalous data; Tier 2 systems initialized with mismatched governing equations or incomplete operator libraries would maintain internal consistency with their prescribed formalism while struggling to invent new state variables; and biologically inspired Tier 3 architectures — if equipped with plasticity and architectural adaptation — can be directly tested for whether they reorganize internal representations in response to persistent prediction errors more flexibly than Tiers 1 and 2. Such a controlled benchmark would operationalize the hypothesized paradigm-bound ceiling into an experimentally falsifiable quantity.

Third, **ethical frameworks for emergent intelligence** must be developed before Tier 3 systems achieve substantial autonomy. The capacity for continual on-chip plasticity and evolutionary architectural adaptation in biologically inspired and neuromorphic systems introduces a distinct risk profile: a system that reorganizes its own neural structure through embodied experience may generate goals or behavioral patterns unanticipated by its designers. Tier-specific governance models that acknowledge the distinct relationship each intelligence type bears to truth, autonomy, and alignment are urgently needed.

The three-tier taxonomy does not claim to be the final word on the classification of artificial minds. What it offers is a principled starting point — one that grounds the conversation about AI’s future in the epistemic foundations of its present. Understanding what intelligence *is* precedes and constrains every ambition about what intelligence *might become*.

---